\documentclass{article}
\usepackage[T1]{fontenc}
\usepackage{microtype,graphicx,booktabs,xspace}
\usepackage[table]{xcolor}
\usepackage{amsmath,amssymb,amsthm,bm}
\usepackage{algorithm,algorithmic}
\usepackage[preprint]{icml2027}
\usepackage[hyperfootnotes=false]{hyperref}
\definecolor{ice}{HTML}{E7F3FB}
\definecolor{MLblue}{HTML}{164887}
\newcommand{\method}{GridPC\xspace}

\hypersetup{hidelinks,pdfauthor={Muquan Yu, Yizhou Yu},
 pdftitle={GridPC: Scalable Predictive Coding via Multigrid Credit Assignment}}
\icmltitlerunning{GridPC: Scalable Predictive Coding via Multigrid Credit Assignment}
\makeatletter
\renewcommand{\ICML@preprint}{\textit{Preprint.}}
\ifdefined\Gread@transgroupfalse
  \let\Gread@transgrouptrue\Gread@transgroupfalse
\fi
\makeatother

\begin{document}
\twocolumn[
\icmltitle{GridPC: Scalable Predictive Coding via Multigrid Credit Assignment}
\begin{icmlauthorlist}
\icmlauthor{Muquan Yu}{hku}
\icmlauthor{Yizhou Yu}{hku}
\end{icmlauthorlist}
\icmlaffiliation{hku}{School of Computing and Data Science, The University of Hong Kong}
\icmlcorrespondingauthor{Muquan Yu}{muquan.yu@connect.hku.hk}
\icmlcorrespondingauthor{Yizhou Yu}{yizhouy@acm.org}
\icmlkeywords{Predictive coding, multigrid, credit assignment, local learning}
\vskip 0.1in
]
{\raggedright\printAffiliationsAndNotice{}}
\enlargethispage{\baselineskip}
\begin{abstract}
Predictive coding (PC) offers a biologically motivated neural network training alternative to gradient backpropagation (BP) through local prediction errors.
However, the output loss can only influence one additional layer per PC update, hindering its effect on layers near the input and slowing training convergence as network depth grows.
We observe that network blocks can be represented as a sequence of nodes on a grid along network depth, and that coarsening this grid allows a single PC update to span multiple blocks.
Building on this insight, we propose \textbf{\method}, a multigrid framework for efficiently training deep networks with predictive coding.
We formulate the training problem using an augmented Lagrangian and compute its dual update through multigrid credit assignment, where the solution to each coarse-grid approximation initializes the solution on the next finer grid, allowing credit to reach blocks near the input in substantially fewer steps.
To accelerate coarse-grid updates and prolongation, we further introduce first-order credit transfer, which uses a single local derivative evaluation to approximate the chain of Jacobian multiplications governing credit transfer across network blocks.
Together, these designs enable scalable neural network training with an accuracy comparable to BP.
To our knowledge, \method is the first to scale predictive coding to 50-layer networks on ImageNet-1K, achieving accuracy within 1 percentage point of backpropagation while requiring up to $3.9\times$ the training time.

\end{abstract}

\section{Introduction}
\label{sec:intro}
\begin{figure}[t]
\centering
\includegraphics[width=\columnwidth]{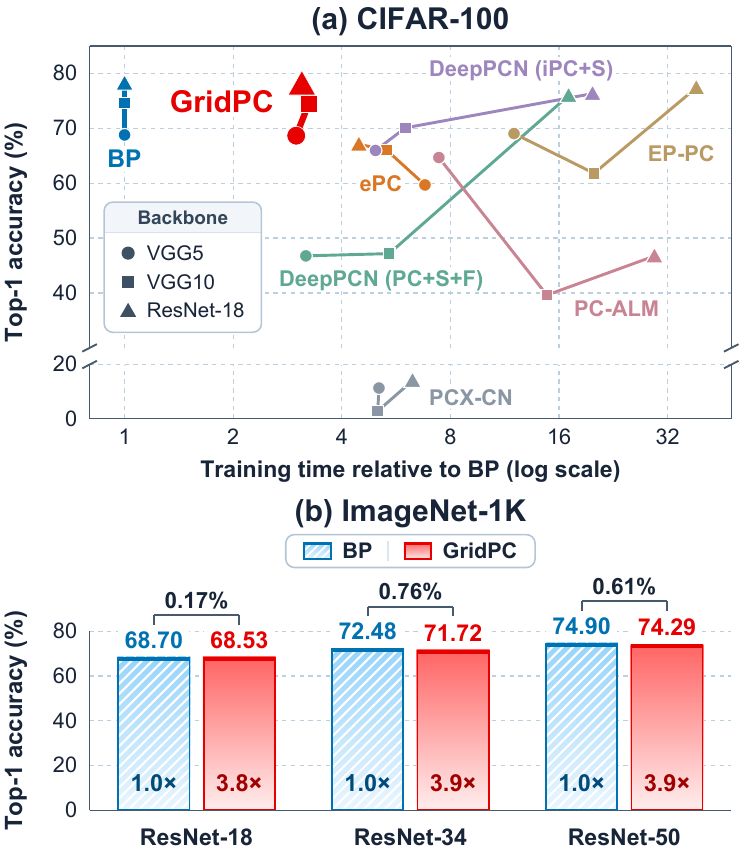}
\caption{\textbf{Classification accuracy and training efficiency of \method.} (a) Comparison across backbones on CIFAR-100. (b) Scaling on ImageNet-1K, with accuracy gaps above bars and relative step times inside bars. \method achieves accuracy comparable to backpropagation (BP) while substantially reducing the training overhead of predictive coding.}
\label{fig:teaser}
\end{figure}

\begin{figure*}[t]
\centering
\includegraphics[width=\textwidth]{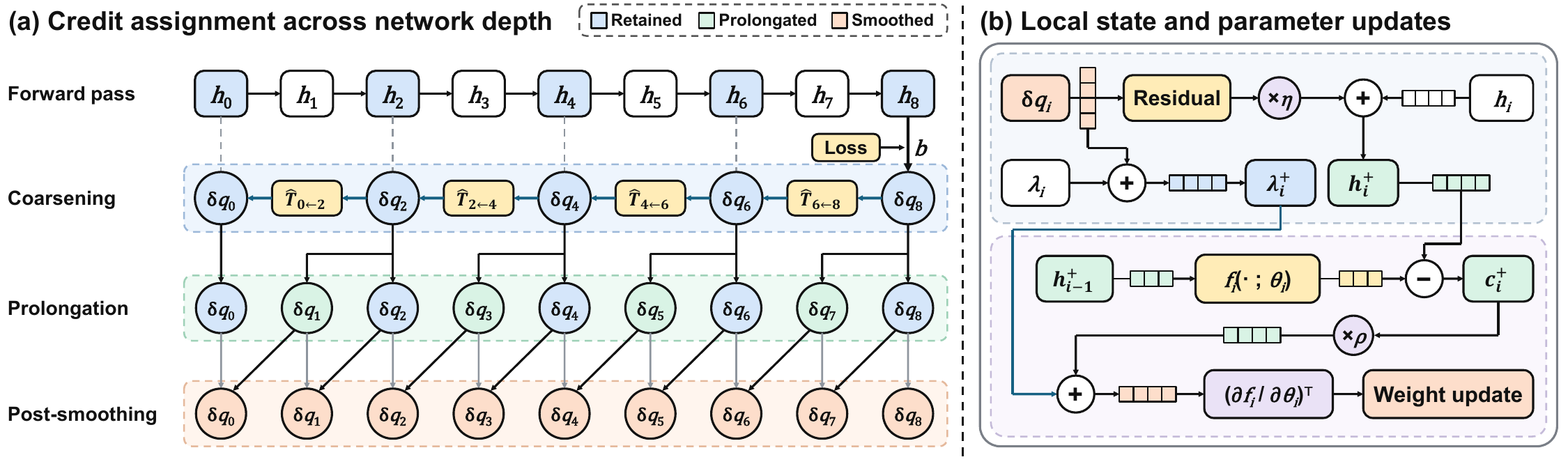}
\caption{\textbf{Multigrid credit assignment and local learning.} (a) The forward pass computes block activities and evaluates the output loss, yielding an initial residual nonzero only at the output block. Recursive coarsening projects the residual onto coarser grids along network depth. After a coarse-grid solve, prolongation and parallel post-smoothing refine credit across finer grids. (b) The credit increment updates local Lagrange multipliers and block activities, after which each block recomputes its prediction error to update weights locally.}
\label{fig:overview}
\end{figure*}

Predictive coding (PC) offers a biologically motivated alternative to gradient backpropagation (BP)~\citep{Rumelhart_1986} by updating each layer using local prediction errors~\citep{Rao_1999,friston2005theory}.
Minimizing the output loss with PC requires solving a nonlinear optimization problem over all network weights through these local updates~\citep{whittington2017approximation,millidge2020predictivecodingapproximatesbackprop,salvatori2022graphs,song2024prospective}.
In standard PC, the output loss can influence at most one additional layer per update step, delaying its effect on network weights near the input and slowing convergence as network depth grows~\citep{frieder2022convergence,pinchetti2025bench,innocenti2026limits}.
Recent methods improve the stability and convergence of PC through depth-aware parameterization, precision weighting, or error-based optimization~\citep{innocenti2025mupcscalingpredictivecoding,qi2026deeper,ha2026meta}, yet scalable network training still remains challenging.

Multigrid methods~\citep{Brandt_1977,briggs2000multigrid,trottenberg2001multigrid} accelerate convergence by solving a problem on a hierarchy of grids at different resolutions, and the solution to the smaller approximate problem on a coarse grid provides a good initialization for further local refinement on the next finer grid.
In PC, the sequence of network blocks from the input to the output naturally defines a one-dimensional grid along the network depth.
As each coarse grid retains a subset of nodes in the finer grid, network blocks steps away in the finer grid become neighbors in the coarse grid.
A single coarse grid update can thus span what would otherwise require multiple successive updates on the finer grid, allowing the output loss to influence network weights near the input in fewer steps.
Through recursive coarsening, the number of steps required to span $n$ deep network blocks can be reduced from $\mathcal{O}(n)$ to $\mathcal{O}(\log n)$.

Building on this idea, we propose \textbf{\method}, a multigrid framework for efficiently training deep neural networks with PC.
We first formulate PC using an augmented Lagrangian~\citep{lecun1988framework,seely2026alm} and separate the dual update of Lagrange multipliers from the primal update of neural activities.
To transfer credit from the output to blocks near the input in fewer steps, \method reformulates the dual update as a hierarchy of multigrid credit assignment problems on successively coarser grids.
With one network block per grid node on the finest grid, successive coarsening allows each local update on the coarsest grid to affect an increasing number of blocks in the original network.
On the coarsest grid, only a constant number of updates are performed to solve an approximation of the original credit assignment problem.
At each successively finer level, the solution from preceding coarser grid is extended to intervening blocks through prolongation, providing a good initialization on the finer grid.
The resulting credit estimates on the finest grid finally determine the update of the Lagrange multipliers and guide the subsequent network weight updates.

To accelerate multigrid credit assignment while maintaining accurate credit estimates, we further introduce first-order credit transfer for the coarse-grid update and prolongation process of \method.
Exact credit transfer across multiple blocks of the original network involves a chain of Jacobian multiplications that becomes increasingly expensive to evaluate as the grid coarsens.
Our first-order credit transfer method approximates this product as a weighted sum of an identity matrix and the transposed Jacobian of a single representative block, with coefficients calibrated through regularized least squares to preserve the direction and magnitude of the transferred credit.
The resulting transfer operator requires only a single local derivative evaluation, substantially reducing the computational cost of multigrid credit assignment and enabling faster PC training in deep networks.

Across datasets and architectures, \method consistently achieves accuracy comparable to BP while substantially reducing the training overhead of predictive coding, as shown in Figure~\ref{fig:teaser}.
On CIFAR-100 and Tiny-ImageNet, \method outperforms prior PC methods on VGG10 and ResNet-18 while requiring at most $3.2\times$ the training time of BP.
With ResNet-18 on Tiny-ImageNet, \method exceeds BP by 1.47\% in top-1 accuracy.
In the other five settings, it trails BP by at most 0.46\%.
To our knowledge, \method is the first to scale predictive coding to 50-layer networks on ImageNet-1K, keeping the accuracy gap compared to BP below 0.76\% on ResNet-18, ResNet-34, and ResNet-50 at no more than $3.9\times$ the training time.
These results show that multigrid credit assignment mitigates the convergence bottleneck of PC and substantially narrows the gap between predictive coding and BP in deep networks.

\section{Related Work}
\label{sec:related}
\begin{figure}[t]
\centering
\includegraphics[width=\columnwidth]{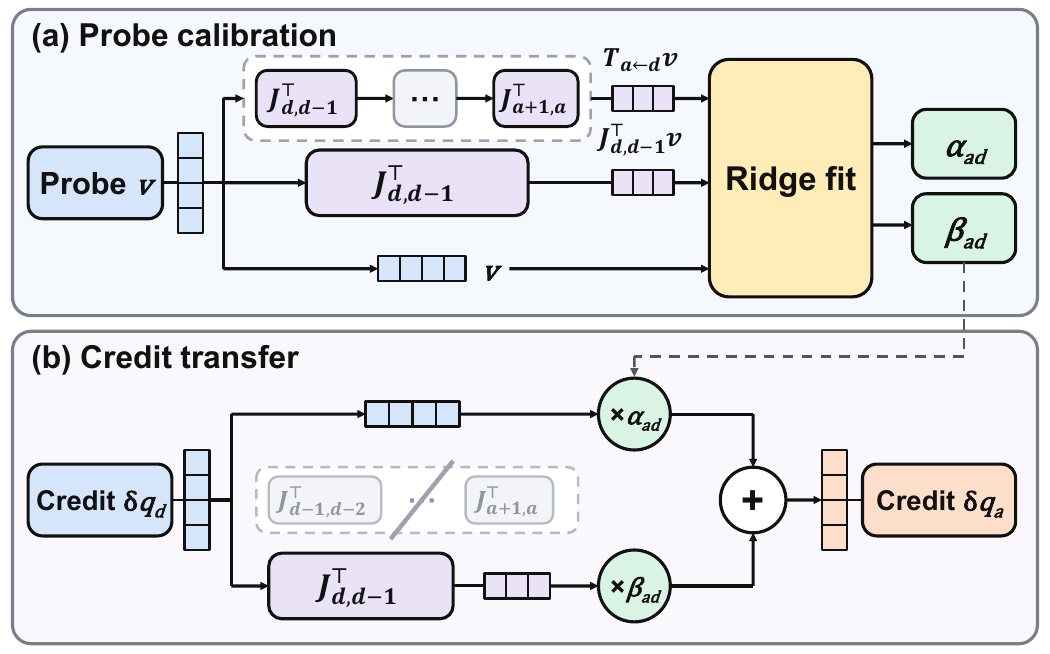}
\caption{\textbf{First-Order Credit Transfer.} (a) Regularized least squares fits the coefficients on random probe vectors by matching the multi-block Jacobian product with a weighted sum of the identity and the transposed Jacobian of a representative block. (b) Credit transfer applies this weighted sum to incoming credit.}
\label{fig:operators}
\end{figure}
\paragraph{Local learning.}
Hebbian plasticity relates synaptic changes to pre- and postsynaptic activity~\citep{Oja_1982,bcm1982}.
Supervised learning rules incorporate task information through feedback projections~\citep{Lillicrap_2016,nokland2016direct}, layerwise targets~\citep{lee2014difference,meulemans2020target}, or auxiliary losses~\citep{nokland2019local,belilovsky2020greedy}.
Equilibrium propagation estimates gradients from perturbed equilibria~\citep{Scellier_2017,laborieux2021ep}, whereas predictive coding derives local updates from inferred activities and prediction errors~\citep{Rao_1999,bogacz2017tutorial,whittington2017approximation,song2024prospective}.

\paragraph{Predictive coding networks.}
Prior predictive coding networks base on BP equivalence~\citep{millidge2020predictivecodingapproximatesbackprop,song2020exact,salvatori2021exact,Rosenbaum_2022} and inference dynamics~\citep{frieder2022convergence,millidge2022framework,innocenti2026limits,vanzwol2026predictivecodingnetworksinference}.
Recent variants interleave inference and learning~\citep{salvatori2024ipc}, stabilize deep error propagation~\citep{innocenti2025mupcscalingpredictivecoding,qi2026deeper,ha2026meta}, optimize errors directly~\citep{goemaere2026epc}, or derive closed-form Gaussian updates~\citep{baskakovs2026closed}.
Feedback shortcuts~\citep{casnici2026direct,mohammadi2026highways} and boundary-first schedules~\citep{li2026studyhiddenstateoptimizationorder} accelerate state inference, while ImageNet studies explore centered equilibrium propagation~\citep{kerjan2026imagenet} and natural-gradient generative modeling~\citep{beumer2026natural}.

\paragraph{Multigrid and first-order approximations.}
Multigrid combines fine-grid smoothing with coarse-grid corrections~\citep{Brandt_1977,briggs2000multigrid,trottenberg2001multigrid,falgout2014mgrit,manteuffel2019reduction}, motivating multiresolution architectures~\citep{ke2017multigrid,He_2019,eliasof2023mgic}, multilevel optimization~\citep{planta2021mgopt}, and layer-parallel training~\citep{gunther2020layer,kirby2020nonlinear,jiang2026parallel}.
Cascadic variants omit pre-smoothing via one-way coarse-to-fine prolongation and post-smoothing~\citep{bornemann1996cascadic,shaidurov1996cascadic,braess1999cascadic}, akin to multilevel initialization across network depth~\citep{chang2018multilevel,cyr2019multilevel}.
First-order approximations omit higher-order derivatives in optimization and meta-learning~\citep{beck2017first,finn2017maml,nichol2018firstorder}, architecture search~\citep{liu2019darts}, implicit differentiation~\citep{lorraine2020optimizing,fung2022jfb}, and residual gradient propagation~\citep{veit2016residual,fagnou2025highway}.

\section{Methods}
\label{sec:method}

\subsection{Predictive Coding Based on Augmented Lagrangian}
\label{sec:setup}

\begin{table*}[t]
\centering
\caption{\textbf{\method performance comparison on CIFAR-100.} Top-1 and Top-5 denote accuracy (\%), and Time is relative to BP.}
\label{tab:cifar}\small
\renewcommand{\arraystretch}{1.18}\newcommand{\scores}{\begin{tabular}{lrrrrrrrrr}\toprule
 & \multicolumn{3}{c}{VGG5} & \multicolumn{3}{c}{VGG10} & \multicolumn{3}{c}{ResNet-18}\\
\cmidrule(lr){2-4}\cmidrule(lr){5-7}\cmidrule(lr){8-10}
Method & Top-1$\uparrow$ & Top-5$\uparrow$ & Time$\downarrow$ & Top-1$\uparrow$ & Top-5$\uparrow$ & Time$\downarrow$ & Top-1$\uparrow$ & Top-5$\uparrow$ & Time$\downarrow$\\\midrule
BP & $68.78$ & $89.73$ & $1.0\times$ & $74.59$ & $92.99$ & $1.0\times$ & $78.17$ & $94.10$ & $1.0\times$\\
\midrule
PCX-CN & $11.34$ & $30.20$ & $5.1\times$ & $2.83$ & $8.76$ & $5.0\times$ & $14.08$ & $35.52$ & $6.3\times$\\
DeepPCN (PC+S+F) & $46.76$ & $75.50$ & $3.2\times$ & $47.17$ & $74.80$ & $5.4\times$ & $75.94$ & $93.52$ & $17.0\times$\\
ePC & $59.67$ & $81.84$ & $6.8\times$ & $66.04$ & $88.33$ & $5.3\times$ & $67.06$ & $89.76$ & $4.5\times$\\
PC-ALM & $64.66$ & $84.75$ & $7.4\times$ & $39.62$ & $67.25$ & $14.8\times$ & $46.73$ & $73.19$ & $29.4\times$\\
DeepPCN (iPC+S) & $65.95$ & $85.66$ & $5.0\times$ & $70.07$ & $91.52$ & $6.0\times$ & $76.30$ & $93.74$ & $19.8\times$\\
EP-PC & $\mathbf{69.03}$ & $89.63$ & $12.0\times$ & $61.80$ & $85.53$ & $20.0\times$ & $77.36$ & $93.64$ & $38.4\times$\\
\midrule\rowcolor{ice}
\textbf{\method} & $68.64$ & $\mathbf{89.72}$ & $\mathbf{3.0}\bm{\times}$ & $\mathbf{74.50}$ & $\mathbf{92.79}$ & $\mathbf{3.2}\bm{\times}$ & $\mathbf{77.99}$ & $\mathbf{93.94}$ & $\mathbf{3.1}\bm{\times}$\\
\bottomrule\end{tabular}}\setlength{\tabcolsep}{0pt}\sbox0{\scores}\setlength{\tabcolsep}{\dimexpr(\linewidth-\wd0-0.1pt)/20\relax}\scores
\end{table*}

\paragraph{Network blocks and prediction errors.}
Consider a network consisting of an input stem $f_0$ followed by a sequence of $n$ blocks $f_1,\ldots,f_n$.
Each block $f_i(\cdot;\bm{\theta}_i)$ is parameterized by trainable weights $\bm{\theta}_i$.
Given a minibatch $(\mathbf{x},\mathbf{y})$, a forward pass through the network initializes neural activities as $\mathbf{h}_i=f_i(\mathbf{h}_{i-1};\bm{\theta}_i)$ for $i=0,\ldots,n$, with $\mathbf{h}_{-1}=\mathbf{x}$.
During training, weights of the network are kept fixed when neural activities are being optimized.
The local prediction error at block $i$ is defined as $\mathbf{c}_i(\mathbf{h})=\mathbf{h}_i-f_i(\mathbf{h}_{i-1};\bm{\theta}_i)$.
Stacking the neural activities and prediction errors across blocks yields the neural activity vector $\mathbf{h}$ and the prediction error vector $\mathbf{c}(\mathbf{h})=\mathbf{h}-\mathbf{f}(\mathbf{h},\mathbf{x})$.
The optimization of neural activities can be formulated as a constrained optimization problem~\citep{lecun1988framework,seely2026alm}:
\begin{equation}
    \min_{\mathbf{h}}\;\ell(\mathbf{h}_n,\mathbf{y})
    \quad \text{subject to} \quad
    \mathbf{c}(\mathbf{h})=\mathbf{0},
    \label{eq:constrained}
\end{equation}
where $\ell(\mathbf{h}_n,\mathbf{y})$ is the classification loss of the minibatch.

\paragraph{Augmented Lagrangian and optimality conditions.}
Introducing Lagrange multipliers $\bm{\lambda}$ for the prediction error constraints, we reformulate Equation~\eqref{eq:constrained} as a minimax problem using an augmented Lagrangian~\citep{hestenes1969multiplier,powell1969method,seely2026alm}:
\begin{equation}
    \begin{gathered}
        \min_{\mathbf{h}}\max_{\bm{\lambda}}\;
        \mathcal{L}_\rho(\mathbf{h},\bm{\lambda}),\\
        \mathcal{L}_\rho(\mathbf{h},\bm{\lambda})
        =\ell(\mathbf{h}_n,\mathbf{y})
        +\bm{\lambda}^\top\mathbf{c}(\mathbf{h})
        +\frac{\rho}{2}\|\mathbf{c}(\mathbf{h})\|^2,
    \end{gathered}
    \label{eq:alm}
\end{equation}
where neural activities $\mathbf{h}$ are the primal variables, Lagrange multipliers $\bm{\lambda}$ are the dual variables, and $\rho>0$ denotes the penalty coefficient.
We solve this minimax problem for $\mathbf{h}$ and $\bm{\lambda}$ using alternating primal--dual updates~\citep{bertsekas1982constrained}, where
the dual update adjusts the dual variables $\bm{\lambda}$ with the primal variables $\mathbf{h}$ fixed, and the subsequent primal update adjusts $\mathbf{h}$ with $\bm{\lambda}$ fixed.

A solution $(\mathbf{h},\bm{\lambda})$ to Equation~\eqref{eq:alm} must satisfy the following first-order optimality conditions~\citep{bertsekas1982constrained}:
\begin{align}
    \nabla_{\mathbf{h}}\mathcal{L}_\rho
    &=\mathbf{A}\mathbf{q}-\mathbf{b}=\mathbf{0},
    \quad \mathbf{A}=\mathbf{I}-\mathbf{J}^\top,
    \label{eq:primal}\\
    \nabla_{\bm{\lambda}}\mathcal{L}_\rho
    &=\mathbf{c}(\mathbf{h})=\mathbf{0},
    \label{eq:dual}
\end{align}
where $\mathbf{q}=\bm{\lambda}+\rho\mathbf{c}(\mathbf{h})$ is the credit vector, $\mathbf{J}=\partial \mathbf{f}(\mathbf{h},\mathbf{x})/\partial\mathbf{h}$ is the Jacobian of the stacked predictions, and $\mathbf{b}=-\nabla_{\mathbf{h}}\ell(\mathbf{h}_n,\mathbf{y})$ is the negative loss gradient.

\paragraph{Dual update through multigrid credit assignment.}
To update the dual variables $\bm{\lambda}$, we first initialize the neural activities $\mathbf{h}$ through a forward pass~\citep{Rosenbaum_2022,seely2026alm}.
The initialized neural activities satisfy the optimality condition in Equation~\eqref{eq:dual}, implying $\mathbf{q}=\bm{\lambda}+\rho\mathbf{c}(\mathbf{h})=\bm{\lambda}$.
We can therefore update $\bm{\lambda}$ by solving the other optimality condition in Equation~\eqref{eq:primal} for $\mathbf{q}$.
With the primal variables $\mathbf{h}$ fixed during the dual update, $\mathbf{A}$, $\mathbf{b}$, and $\mathbf{c}(\mathbf{h})$ remain constant, so a correction $\delta\bm{\lambda}$ to the dual variables induces an equal credit correction $\delta\mathbf{q}=\delta\bm{\lambda}$.
Substituting the corrected credit vector $\mathbf{q}+\delta\mathbf{q}$ into the primal stationarity condition in Equation~\eqref{eq:primal} yields
\begin{equation}
    \mathbf{A}\delta\mathbf{q}=\mathbf{r},
    \qquad \mathbf{r}=\mathbf{b}-\mathbf{A}\mathbf{q},
    \label{eq:system}
\end{equation}
where $\mathbf{r}$ is the residual vector.
Solving Equation~\eqref{eq:system} for the credit correction $\delta\mathbf{q}$, we obtain the updated dual multipliers
\begin{equation}
\bm{\lambda}^{+}=\bm{\lambda}+\delta\mathbf{\lambda}=\bm{\lambda}+\delta\mathbf{q}.
\end{equation}
As the only nonzero blocks of $\mathbf{J}$ are $\mathbf{J}_{i+1,i}=\partial f_{i+1}/\partial\mathbf{h}_i$ for $i=0,\ldots,n-1$, $\mathbf{A}=\mathbf{I}-\mathbf{J}^{\top}$ is block upper bidiagonal with identity submatrices on the diagonal and $-\mathbf{J}_{i+1,i}^{\top}$ on the first superdiagonal.
This block structure allows local credit updates, as each block $i<n$ requires information only from itself and the adjacent block $i+1$.
However, even when all blocks are updated in parallel, credit can propagate by at most one block toward the input per iteration.

Since multigrid coarsening along network depth allows credit to reach blocks near the input in substantially fewer update steps while preserving local learning, \method exploits the multigrid hierarchy to solve Equation~\eqref{eq:system} for $\delta\mathbf{q}$, yielding the updated credit vector $\mathbf{q}^{+}=\mathbf{q}+\delta\mathbf{q}$ for the subsequent primal update.
Details of the \method multigrid algorithm are provided in Section~\ref{sec:grid} and Figure~\ref{fig:overview}(a).

\paragraph{Primal update.}
After the dual update, Equation~\eqref{eq:primal} gives the gradient of the augmented Lagrangian with respect to the primal variables $\mathbf{h}$ as:
\begin{equation}
\nabla_{\mathbf{h}}\mathcal{L}_\rho(\mathbf{h},\bm{\lambda}^{+})=\mathbf{A}\mathbf{q}^{+}-\mathbf{b}.
\end{equation}
Given the block upper bidiagonal structure of $\mathbf{A}$, the gradient at block $i$ can be written as:
\begin{equation}
    \begin{aligned}
        \nabla_{\mathbf{h}_i}\mathcal{L}_\rho
        (\mathbf{h},\bm{\lambda}^{+})
        &=(\mathbf{A}\mathbf{q}^{+})_i-\mathbf{b}_i\\
        &=\mathbf{q}_i^{+}
        -\mathbf{J}_{i+1,i}^{\top}\mathbf{q}_{i+1}^{+}
        -\mathbf{b}_i,
    \end{aligned}
    \label{eq:local_primal_grad}
\end{equation}
\method updates the neural activities through a single local gradient descent step, as shown in Figure~\ref{fig:overview}(b):
\begin{equation}
    \begin{aligned}
        \mathbf{h}_i^{+}
        &=\mathbf{h}_i-\eta\nabla_{\mathbf{h}_i}
        \mathcal{L}_\rho(\mathbf{h},\bm{\lambda}^{+})\\
        &=\mathbf{h}_i+\eta\big(
        \mathbf{b}_i-\mathbf{q}_i^{+}
        +\mathbf{J}_{i+1,i}^{\top}\mathbf{q}_{i+1}^{+}
        \big),
    \end{aligned}
    \label{eq:move}
\end{equation}
where $\eta>0$ is the step size for the activity update and the last term is omitted for $i=n$.
This update is also local because each block $i<n$ requires information only from itself and the adjacent block $i+1$.

\paragraph{Network weight update.}
Since $\mathbf{q}^{+}$ was computed using the prediction errors at $\mathbf{h}$ while subsequent primal update may further introduce nonzero prediction errors at the updated $\mathbf{h}^{+}$,
each block re-evaluates its prediction error at the updated neural activities $\mathbf{h}^{+}$ and combines it with the updated $\bm{\lambda}_i^{+}$ to obtain the credit for its weight update:
\begin{equation}
    \mathbf{q}_i^{\mathrm{learn}}
    =\bm{\lambda}_i^{+}+\rho\mathbf{c}_i(\mathbf{h}^{+}).
    \label{eq:learn}
\end{equation}
With $\mathbf{h}^{+}$ and $\bm{\lambda}^{+}$ fixed, the augmented Lagrangian in Equation~\eqref{eq:alm} depends on $\bm{\theta}_i$ only through $\mathbf{c}_i(\mathbf{h}^{+})$.
Each block can therefore compute the gradient of the augmented Lagrangian with respect to its weights locally as
\begin{equation}
    \nabla_{\bm{\theta}_i}\mathcal{L}_\rho(\mathbf{h}^{+},\bm{\lambda}^{+})
    =-\left(
    \frac{\partial f_i(\mathbf{h}_{i-1}^{+};\bm{\theta}_i)}
    {\partial\bm{\theta}_i}
    \right)^\top
    \mathbf{q}_i^{\mathrm{learn}},
    \label{eq:local}
\end{equation}
where $\mathbf{h}_{-1}^{+}=\mathbf{x}$.
The network weight update is local because each block requires only the activity $\mathbf{h}_{i-1}^{+}$ from the preceding block and its own credit $\mathbf{q}_i^{\mathrm{learn}}$.
These gradients are then used to update the network weights in parallel.

\subsection{Multigrid Credit Assignment}
\label{sec:grid}

\begin{table*}[t]
\centering
\caption{\textbf{\method performance comparison on Tiny-ImageNet.} Top-1 and Top-5 denote accuracy (\%), and Time is relative to BP.}
\label{tab:tiny}\small
\renewcommand{\arraystretch}{1.18}\newcommand{\scores}{\begin{tabular}{lrrrrrrrrr}\toprule
 & \multicolumn{3}{c}{VGG5} & \multicolumn{3}{c}{VGG10} & \multicolumn{3}{c}{ResNet-18}\\
\cmidrule(lr){2-4}\cmidrule(lr){5-7}\cmidrule(lr){8-10}
Method & Top-1$\uparrow$ & Top-5$\uparrow$ & Time$\downarrow$ & Top-1$\uparrow$ & Top-5$\uparrow$ & Time$\downarrow$ & Top-1$\uparrow$ & Top-5$\uparrow$ & Time$\downarrow$\\\midrule
BP & $50.10$ & $73.92$ & $1.0\times$ & $52.87$ & $75.15$ & $1.0\times$ & $52.69$ & $76.07$ & $1.0\times$\\
\midrule
PCX-CN & $11.41$ & $29.66$ & $6.8\times$ & $0.50$ & $2.56$ & $5.6\times$ & $0.50$ & $2.62$ & $5.3\times$\\
DeepPCN (iPC+S) & $44.85$ & $69.41$ & $5.0\times$ & $45.04$ & $70.74$ & $5.2\times$ & $51.80$ & $76.18$ & $9.9\times$\\
ePC & $45.60$ & $70.17$ & $5.1\times$ & $41.13$ & $66.70$ & $3.9\times$ & $44.87$ & $69.16$ & $3.7\times$\\
PC-ALM & $45.88$ & $70.80$ & $11.3\times$ & $38.30$ & $63.07$ & $19.4\times$ & $34.22$ & $61.09$ & $34.8\times$\\
DeepPCN (PC+S+F) & $46.80$ & $71.29$ & $2.9\times$ & $47.62$ & $73.02$ & $5.0\times$ & $42.46$ & $69.00$ & $33.1\times$\\
EP-PC & $49.35$ & $\mathbf{73.63}$ & $21.6\times$ & $43.90$ & $67.47$ & $28.8\times$ & $53.38$ & $77.30$ & $76.7\times$\\
\midrule\rowcolor{ice}
\textbf{\method} & $\mathbf{49.64}$ & $73.54$ & $\mathbf{2.7}\bm{\times}$ & $\mathbf{52.68}$ & $\mathbf{75.14}$ & $\mathbf{2.6}\bm{\times}$ & $\mathbf{54.16}$ & $\mathbf{77.63}$ & $\mathbf{2.6}\bm{\times}$\\
\bottomrule\end{tabular}}\setlength{\tabcolsep}{0pt}\sbox0{\scores}\setlength{\tabcolsep}{\dimexpr(\linewidth-\wd0-0.1pt)/20\relax}\scores
\end{table*}

\begin{table*}[t]
\centering
\caption{\textbf{\method performance comparison on ImageNet-1K.} $\Delta$ denotes accuracy difference from BP (\%). Time is relative to BP.}
\label{tab:large}\small
\renewcommand{\arraystretch}{1.18}\newcommand{\scores}{\begin{tabular}{lrrrrrrr}\toprule
 & \multicolumn{2}{c}{BP} & \multicolumn{2}{c}{\textbf{\method}} & \multicolumn{2}{c}{Difference ($\Delta$)} & \\
\cmidrule(lr){2-3}\cmidrule(lr){4-5}\cmidrule(lr){6-7}
Model & Top-1$\uparrow$ & Top-5$\uparrow$ & Top-1$\uparrow$ & Top-5$\uparrow$ & Top-1 & Top-5 & Time$\downarrow$\\\midrule
ResNet-18 & $68.70$ & $88.59$ & $68.53$ & $88.61$ & $-0.17$ & $+0.02$ & $3.8\times$\\
ResNet-34 & $72.48$ & $90.89$ & $71.72$ & $90.35$ & $-0.76$ & $-0.54$ & $3.9\times$\\
ResNet-50 & $74.90$ & $92.43$ & $74.29$ & $91.92$ & $-0.61$ & $-0.51$ & $3.9\times$\\
\bottomrule\end{tabular}}\setlength{\tabcolsep}{0pt}\sbox0{\scores}\setlength{\tabcolsep}{\dimexpr(\linewidth-\wd0-0.1pt)/16\relax}\scores
\end{table*}

To compute the credit correction $\delta\mathbf{q}$ in Equation~\eqref{eq:system}, \method performs multigrid credit assignment~\citep{bornemann1996cascadic,braess1999cascadic}, as shown in Figure~\ref{fig:overview}(a).
The process begins with successive coarsening to construct a hierarchy of grids at different resolutions along network depth.
On the coarsest grid, a few Jacobi iterations solve an approximation of the original credit assignment problem.
The resulting solution is extended to the next finer grid through prolongation and further refined by post-smoothing.
Repeating prolongation and post-smoothing across successively finer grids yields the credit correction on the original network for the dual update.

\paragraph{Grid Coarsening.}
\method constructs a hierarchy of grids $\mathcal{G}_0\supset\mathcal{G}_1\supset\cdots\supset\mathcal{G}_J$ at different resolutions along network depth.
The finest grid $\mathcal{G}_0=\{0,\ldots,n\}$ represents the original network, where each network block is a grid node.
Each coarser grid $\mathcal{G}_{j+1}$ retains a subset of the nodes in $\mathcal{G}_j$, allowing neighboring nodes to span progressively more blocks of the original network.

After initialization using a forward pass through the network, $\mathbf{c}(\mathbf{h})=\mathbf{0}$, and initializing the dual variables to $\bm{\lambda}=\mathbf{0}$ yields $\mathbf{q}=\mathbf{0}$.
The initial residual in Equation~\eqref{eq:system} therefore reduces to $\mathbf{r}=\mathbf{b}$.
Since the classification loss depends only on $\mathbf{h}_n$, the residual is nonzero only at the output node.
To preserve all nonzero entries of the residual during coarsening, \method retains the output node on every grid and defines the coarse-grid residual vector as
\begin{equation}
    \mathbf{r}_{j+1,i}=\mathbf{r}_{j,i},
    \qquad i\in\mathcal{G}_{j+1},
    \label{eq:restriction}
\end{equation}
where $\mathbf{r}_{j,i}$ is the node $i$ residual on grid $\mathcal{G}_j$, with $\mathbf{r}_{0,i}=\mathbf{b}_i$.

\paragraph{Solving the Coarse-Grid System.}
To formulate the credit assignment problem on each coarse grid, consider two consecutive nodes $a<d$ on $\mathcal{G}_j$.
The block upper bidiagonal structure of $\mathbf{A}$ allows Equation~\eqref{eq:system} to be written as
\begin{equation}
    \delta\mathbf{q}_i
    -\mathbf{J}_{i+1,i}^{\top}\delta\mathbf{q}_{i+1}
    =\mathbf{r}_i.
    \label{eq:block_system}
\end{equation}
Since the initial residual is nonzero only at the output node and coarsening preserves the residual at each retained node, $\mathbf{r}_i=\mathbf{0}$ for all intermediate nodes $a<i<d$.
Successive substitution of Equation~\eqref{eq:block_system} therefore yields

\begin{equation}
    \delta\mathbf{q}_a
    -\mathbf{T}_{a\leftarrow d}\delta\mathbf{q}_d
    =\mathbf{r}_a,
    \label{eq:coarse_row}
\end{equation}
where $\mathbf{T}_{a\leftarrow d}$ describes the credit transfer from node $d$ to node $a$ across the intervening blocks of the original network.
Defining the composite forward mapping $f_{a:d}=f_d\circ\cdots\circ f_{a+1}$, the chain rule gives
\begin{equation}
    \begin{aligned}
    \mathbf{T}_{a\leftarrow d}
    =\left(
    \frac{\partial f_{a:d}(\mathbf{h}_a)}
    {\partial\mathbf{h}_a}
    \right)^\top
    =\mathbf{J}_{a+1,a}^{\top}\cdots
    \mathbf{J}_{d,d-1}^{\top}.
    \end{aligned}
    \label{eq:transfer_def}
\end{equation}
As a result, the credit assignment problem on each coarse grid retains the same block upper bidiagonal structure of Equation~\eqref{eq:system}, which allows the same iterative method to be employed across all grid levels.

Let $\delta\mathbf{q}_{j,a}$ denote the credit correction at node $a$ on grid $\mathcal{G}_j$.
Applying weighted Jacobi iteration~\citep{saad2003iterative} to Equation~\eqref{eq:coarse_row} yields the following local update:
\begin{equation}
    \begin{aligned}
    \delta\mathbf{q}_{j,a}^{(t+1)}
    &=(1-\omega_j)\delta\mathbf{q}_{j,a}^{(t)}\\
    &\quad+\omega_j\big(
    \mathbf{r}_{j,a}
    +\mathbf{T}_{a\leftarrow d}
    \delta\mathbf{q}_{j,d}^{(t)}
    \big),
    \end{aligned}
    \label{eq:jacobi}
\end{equation}
where $\omega_j$ is the Jacobi relaxation factor on grid $\mathcal{G}_j$ and $t$ denotes the iteration index.
At the output node, the update reduces to
$\delta\mathbf{q}_{j,n}^{(t+1)}
=(1-\omega_j)\delta\mathbf{q}_{j,n}^{(t)}
+\omega_j\mathbf{r}_{j,n}$.
On the coarsest grid $\mathcal{G}_J$, a few Jacobi iterations starting from $\delta\mathbf{q}_J^{(0)}=\mathbf{0}$ yield the coarse-grid solution $\delta\mathbf{q}_J$.

\paragraph{Prolongation.}
The solution on the coarsest grid provides a good initialization for credit assignment on the next finer grid through prolongation.
When extending the solution from $\mathcal{G}_{j+1}$ to $\mathcal{G}_j$, the retained nodes preserve their credit corrections, while the rest of the omitted nodes receive credit from their nearest coarse-grid nodes toward the output.
Specifically, for each omitted node $i$, let $\pi_j(i)=\min\{k\in\mathcal{G}_{j+1}:k>i\}$ denote the nearest coarse-grid node toward output.
Since $\mathbf{r}_{j,i}=\mathbf{0}$ for all omitted node $i$, Equation~\eqref{eq:coarse_row} gives the initial credit corrections on the finer grid as
\begin{equation}
    \delta\mathbf{q}_{j,i}^{(0)}
    =
    \begin{cases}
        \delta\mathbf{q}_{j+1,i},
        & i\in\mathcal{G}_{j+1},\\[3pt]
        \mathbf{T}_{i\leftarrow\pi_j(i)}
        \delta\mathbf{q}_{j+1,\pi_j(i)},
        & i\notin\mathcal{G}_{j+1}.
    \end{cases}
    \label{eq:interp}
\end{equation}
As the initialization of each node depends only on the solution from the preceding coarse grid, prolongation can be performed in parallel across all nodes.

\paragraph{Parallel Post-Smoothing.}
Starting from the credit corrections obtained through prolongation, \method performs $\nu_j$ weighted Jacobi iterations of Equation~\eqref{eq:jacobi} to refine the solution on $\mathcal{G}_j$.
Since each node depends only on credit corrections from the preceding iteration, all nodes can be updated in parallel.
The refined solution then provides the initialization for the next finer grid.
Repeating prolongation and post-smoothing until the finest grid is reached yields the credit correction $\delta\mathbf{q}=\delta\mathbf{q}_0$ for the dual update.

\paragraph{Efficiency of Multigrid Credit Assignment.}
Since each coarsening step reduces the number of grid nodes by at least a constant fraction, only $\mathcal{O}(\log n)$ levels are required to reach the coarsest grid.
At each level, all nodes can be updated in parallel with a bounded number of Jacobi iterations.
Consequently, \method allows credit to span $n$ network blocks in only $\mathcal{O}(\log n)$ update steps.

\subsection{First-Order Credit Transfer}
\label{sec:proxy}

\begin{table}[!t]
\centering
\caption{\textbf{\method baseline comparison on ImageNet-1K (ResNet-34).} Top-1 and Top-5 denote accuracy (\%). Time denotes per-epoch training time relative to BP.
PC-ALM and EP-PC are allocated training budgets of 12 and 15 epochs respectively, each corresponding to $5\times$ the training time of \method for 50 epochs.
}
\label{tab:timing}\small\renewcommand{\arraystretch}{1.18}\newcommand{\timingtable}{\begin{tabular}{lrrr}\toprule
Method & Top-1$\uparrow$ & Top-5$\uparrow$ & Time$\downarrow$\\\midrule
BP & $72.48$ & $90.89$ & $1.0\times$\\
\midrule
PCX-CN & $0.16$ & $0.69$ & $18.7\times$\\
PC-ALM & $14.88$ & $32.44$ & $82.0\times$\\
DeepPCN (iPC+S) & $17.53$ & $38.48$ & $14.8\times$\\
ePC & $18.32$ & $38.10$ & $7.7\times$\\
EP-PC & $32.29$ & $58.29$ & $62.5\times$\\
DeepPCN (PC+S+F) & $56.16$ & $79.71$ & $14.3\times$\\
\midrule\rowcolor{ice}
\textbf{\method} & $\mathbf{71.72}$ & $\mathbf{90.35}$ & $\mathbf{3.9}\bm{\times}$\\
\bottomrule\end{tabular}}\setlength{\tabcolsep}{0pt}\sbox0{\timingtable}\setlength{\tabcolsep}{\dimexpr(\linewidth-\wd0-0.15pt)/8\relax}\timingtable\end{table}

Transferring credit from node $d$ to $a$ using the exact operator $\mathbf{T}_{a\leftarrow d}$ requires $d-a$ sequential vector-Jacobian multiplications.
After successive coarsening, neighboring grid nodes can span a number of blocks in the original network, making these sequential computations increasingly expensive.
To accelerate the Jacobi iterations and prolongation, we further introduce a first-order credit transfer method, which approximates $\mathbf{T}_{a\leftarrow d}$ with $\widehat{\mathbf{T}}_{a\leftarrow d}$ and requires only a single local vector-Jacobian multiplication per application after calibration, as shown in Figure~\ref{fig:operators}.

\paragraph{Approximating the Chain of Jacobian Multiplications.}
In networks with residual connections, consider blocks of the form $f_{i+1}(\mathbf{h}_i)=\mathbf{h}_i+g_{i+1}(\mathbf{h}_i)$.
Let $\mathbf{G}_{i+1,i}=\partial g_{i+1}/\partial\mathbf{h}_i$ denote the Jacobian of the residual branch.
Expanding the chain of Jacobian multiplications in Equation~\eqref{eq:transfer_def} using $\mathbf{J}_{i+1,i}^{\top}=\mathbf{I}+\mathbf{G}_{i+1,i}^{\top}$:
\begin{equation}
    \begin{aligned}
    \mathbf{T}_{a\leftarrow d}
    &=\mathbf{I}+\sum_{i=a}^{d-1}\mathbf{G}_{i+1,i}^{\top}\\
    &\quad+\sum_{a\leq i<k<d}
    \mathbf{G}_{i+1,i}^{\top}
    \mathbf{G}_{k+1,k}^{\top}+\cdots.
    \end{aligned}
    \label{eq:first}
\end{equation}
We approximate it to first order using a single local vector-Jacobian multiplication by selecting block $d$ as the representative block and define
\begin{equation}
    \widehat{\mathbf{T}}_{a\leftarrow d}\mathbf{v}
    =\alpha_{ad}\mathbf{v}
    +\beta_{ad}\mathbf{J}_{d,d-1}^{\top}\mathbf{v},
    \label{eq:proxy}
\end{equation}
where $\mathbf{v}$ denotes the incoming credit vector while $\alpha_{ad}$ and $\beta_{ad}$ are scalar coefficients calibrated to preserve the direction and magnitude of the transferred credit.

\paragraph{Coefficient Calibration.}
To preserve the direction and magnitude of the transferred credit, we periodically calibrate $\alpha_{ad}$ and $\beta_{ad}$ using independent standard Gaussian vectors $\mathbf{v}_k$.
For each $\mathbf{v}_k$, we compute the exact response $\mathbf{y}_k=\mathbf{T}_{a\leftarrow d}\mathbf{v}_k$ and the local response $\mathbf{w}_k=\mathbf{J}_{d,d-1}^{\top}\mathbf{v}_k$.
Matching $\alpha\mathbf{v}_k+\beta\mathbf{w}_k$ to $\mathbf{y}_k$ gives the regularized least-squares problem~\citep{hoerl1970ridge}
\begin{equation}
    \min_{\alpha,\beta}\;
    \sum_k\|\mathbf{y}_k-\alpha\mathbf{v}_k
    -\beta\mathbf{w}_k\|_2^2
    +\gamma(\alpha^2+\beta^2),
    \label{eq:ridge}
\end{equation}
where $\gamma>0$ controls the strength of regularization.
Setting the partial derivatives of the objective in Equation~\eqref{eq:ridge} with respect to $\alpha$ and $\beta$ to zero yields
\begin{equation}
    \begin{bmatrix}
        s_{vv}+\gamma & s_{vw}\\
        s_{vw} & s_{ww}+\gamma
    \end{bmatrix}
    \begin{bmatrix}
        \alpha_{ad}\\
        \beta_{ad}
    \end{bmatrix}
    =
    \begin{bmatrix}
        s_{vy}\\
        s_{wy}
    \end{bmatrix},
    \label{eq:normal2x2}
\end{equation}
where $s_{vv}=\sum_k\|\mathbf{v}_k\|_2^2$, $s_{vw}=\sum_k\langle\mathbf{v}_k,\mathbf{w}_k\rangle$, and the remaining sums are defined analogously.

Let $\widehat{\mathbf{y}}_k=\widehat{\mathbf{T}}_{a\leftarrow d}\mathbf{v}_k$ denote the fitted responses.
Equation~\eqref{eq:normal2x2} and the Cauchy--Schwarz inequality imply
\begin{equation}
    \sum_k\langle\widehat{\mathbf{y}}_k,\mathbf{y}_k\rangle\geq 0,
    \qquad
    \sum_k\|\widehat{\mathbf{y}}_k\|_2^2
    \leq\sum_k\|\mathbf{y}_k\|_2^2.
    \label{eq:fit_bounds}
\end{equation}
Therefore, across the calibration vectors, our first-order credit transfer approximately preserves the direction of the transferred credit while preventing excessive amplification of its magnitude.

\section{Experiments}
\label{sec:experiments}

\subsection{Experimental Setup}
\paragraph{Benchmarks and architectures.}
We evaluate \method on CIFAR-100~\citep{krizhevsky2009learning}, Tiny-ImageNet~\citep{le2015tiny}, and ImageNet-1K~\citep{deng2009imagenet} across plain convolutional networks, VGG5 and VGG10~\citep{simonyan2014very}, as well as residual networks, ResNet-18, ResNet-34, and ResNet-50~\citep{he2015residual}.

\paragraph{Baselines and training protocol.}
We compare \method against BP and the predictive coding baselines PCX-CN~\citep{pinchetti2025bench}, ePC~\citep{goemaere2026epc}, DeepPCN~\citep{qi2026deeper}, PC-ALM~\citep{seely2026alm}, and EP-PC~\citep{kerjan2026imagenet}. On each benchmark, all architectures and methods use Nesterov SGD with cosine learning-rate decay and share the same batch size, training epochs, and weight decay. \method uses the exact same learning rate as BP across all architectures on each benchmark, whereas for baselines we further adopt the method-specific hyperparameters from their original papers and sweep learning rates to report the best accuracy.

\paragraph{Training time measurement.}
We measure the average wall-clock time per training step for each method relative to BP on NVIDIA H20 GPUs under identical settings.
Mini-batches are preloaded onto the GPUs to exclude data-loading overhead.
After 50 warm-up steps, we time 500 consecutive training steps and calculate the mean.

\subsection{CIFAR-100}
\paragraph{Implementation details.}
On CIFAR-100, we evaluate VGG5, VGG10, and ResNet-18 following standard conventions~\citep{simonyan2014very,he2015residual,seely2026alm} at $32\times32$ resolution for 100 epochs.

\paragraph{Results.}
As shown in Table~\ref{tab:cifar}, \method achieves top-1 and top-5 accuracy close to BP across all backbones with low training overhead. On VGG5, \method reaches 68.64\% top-1 and 89.72\% top-5 accuracy at $3.0\times$ the training time of BP, compared with 68.78\% and 89.73\% for BP, surpassing EP-PC in top-5 accuracy and approaching it within 0.39\% in top-1 with 75\% lower training time. On deeper networks, \method achieves the highest accuracy among all PC methods. On VGG10, \method attains 74.50\% top-1 and 92.79\% top-5 accuracy at $3.2\times$ the training time of BP, compared with 74.59\% and 92.99\% for BP, exceeding the strongest baseline DeepPCN (iPC+S) by 4.43\% and 1.27\% with 47\% lower training time. On ResNet-18, \method reaches 77.99\% top-1 and 93.94\% top-5 accuracy at $3.1\times$ the training time of BP, compared with 78.17\% and 94.10\% for BP, outperforming EP-PC by 0.63\% and 0.30\% with 92\% lower training time and DeepPCN (iPC+S) by 1.69\% and 0.20\% with 84\% lower training time. Whereas training time relative to BP climbs from $7.4\times$ to $29.4\times$ for PC-ALM and from $3.2\times$ to $17.0\times$ for DeepPCN (PC+S+F) from VGG5 to ResNet-18, \method only requires no more than $3.2\times$ of the BP training time.

\subsection{Tiny-ImageNet}
\paragraph{Implementation details.}
On Tiny-ImageNet, we evaluate VGG5, VGG10, and ResNet-18 following standard conventions~\citep{he2015residual,pinchetti2025bench,qi2026deeper,goemaere2026epc} at $64\times64$ resolution for 50 epochs.

\paragraph{Results.}
As reported in Table~\ref{tab:tiny}, \method achieves the highest top-1 accuracy among all PC methods across all three backbones while requiring no more than $2.7\times$ the training time of BP. On VGG5, \method reaches 49.64\% top-1 and 73.54\% top-5 accuracy at $2.7\times$ the training time of BP, compared with 50.10\% and 73.92\% for BP, exceeding EP-PC by 0.29\% in top-1 accuracy and approaching it within 0.09\% in top-5 with 88\% lower training time. On VGG10, \method attains 52.68\% top-1 and 75.14\% top-5 accuracy at $2.6\times$ the training time of BP, compared with 52.87\% and 75.15\% for BP, surpassing the strongest baseline DeepPCN (PC+S+F) by 5.06\% and 2.12\% with 48\% lower training time and improving over ePC by 11.55\% and 8.44\% with 33\% lower training time. On ResNet-18, \method reaches 54.16\% top-1 and 77.63\% top-5 accuracy at $2.6\times$ the training time of BP, surpassing BP of 52.69\% and 76.07\% by 1.47\% and 1.56\%. It also exceeds EP-PC by 0.78\% and 0.33\% with 97\% lower training time and outperforms DeepPCN (iPC+S) by 2.36\% and 1.45\% with 74\% lower training time. \method improves both accuracy and training speed over prior PC methods while closely tracking BP across depths.

\subsection{ImageNet-1K}
\paragraph{Implementation details.}
On ImageNet-1K, we evaluate ResNet-18, ResNet-34, and ResNet-50 following standard conventions~\citep{simonyan2014very,he2015residual} at $224\times224$ resolution for 50 epochs. For the baseline comparison, we cap total training cost at $5\times$ the 50-epoch training time of \method based on the measured step times, allocating 12 epochs to PC-ALM and 15 epochs to EP-PC.

\paragraph{Results.}
As shown in Table~\ref{tab:large}, \method maintains top-1 and top-5 accuracy within 0.76\% and 0.54\% of BP across all three ResNet architectures on ImageNet-1K while requiring no more than $3.9\times$ its training time. On 18-layer ResNet-18, \method achieves 68.53\% top-1 and 88.61\% top-5 accuracy compared with 68.70\% and 88.59\% for BP, yielding a 0.17\% top-1 gap and a 0.02\% top-5 gain at $3.8\times$ the training time of BP. Increasing depth to 34-layer ResNet-34 raises \method to 71.72\% top-1 and 90.35\% top-5 accuracy compared with 72.48\% and 90.89\% for BP at $3.9\times$ its training time. Scaling further to 50-layer ResNet-50, \method attains 74.29\% top-1 and 91.92\% top-5 accuracy compared with 74.90\% and 92.43\% for BP, narrowing the gaps to 0.61\% and 0.51\% at $3.9\times$ its training time. Deepening from 18 to 50 layers improves \method by 5.76\% in top-1 and 3.31\% in top-5 accuracy alongside the 6.20\% and 3.84\% gains of BP while relative training time changes by only $0.1\times$. To the best of our knowledge, \method is the first predictive coding method to scale to 50-layer networks on ImageNet-1K, achieving accuracy comparable to BP with low training overhead on large-scale visual recognition.

\paragraph{Baseline comparison on ResNet-34.}
Table~\ref{tab:timing} further compares \method against prior PC methods on ImageNet-1K with ResNet-34. \method achieves both the highest accuracy and the lowest training overhead among all PC methods, reaching 71.72\% top-1 and 90.35\% top-5 accuracy at $3.9\times$ the per-epoch training time of BP. Compared with the strongest baseline DeepPCN (PC+S+F), which attains 56.16\% top-1 and 79.71\% top-5 accuracy at $14.3\times$ the per-epoch training time of BP, \method improves top-1 and top-5 accuracy by 15.56\% and 10.64\% with 73\% lower per-epoch training time. It also outperforms EP-PC by 39.43\% in top-1 and 32.06\% in top-5 accuracy with 94\% lower per-epoch training time and exceeds the fastest competing baseline ePC by 53.40\% and 52.25\% with 49\% lower per-epoch training time. Meanwhile, DeepPCN (iPC+S) and PC-ALM reach only 17.53\% and 14.88\% top-1 accuracy despite requiring $14.8\times$ and $82.0\times$ the per-epoch training time of BP, and PCX-CN remains near chance level at 0.16\% top-1 accuracy. These results demonstrate that \method scales effectively to deep residual networks on ImageNet-1K where existing PC methods suffer severe accuracy degradation or prohibitive computational cost.

\section{Conclusion}
We present \method, a multigrid PC training framework that combines coarse-to-fine credit assignment with first-order credit transfer, substantially reducing both the number of updates required to assign PC credit across network depth and the computational cost of coarse-grid updates.
Results across datasets and architectures demonstrate accuracy comparable to BP with low training overhead, validating \method as a promising approach for scalable predictive coding.

\clearpage
\bibliographystyle{icml2027}
\bibliography{references}

@article{whittington2017approximation,
 title={An Approximation of the Error Backpropagation Algorithm in a Predictive Coding Network with Local Hebbian Synaptic Plasticity},
 author={Whittington, James C. R. and Bogacz, Rafal}, journal={Neural Computation},
 volume={29}, number={5}, pages={1229--1262}, year={2017}, doi={10.1162/NECO_a_00949}}

@article{seely2026alm,
 title={Augmented {Lagrangian} Predictive Coding},
 author={Seely, Jeffrey and Gould, Julian},
 journal={\href{https://arxiv.org/abs/2605.31022}{arXiv:2605.31022}}, year={2026}, eprint={2605.31022}, archivePrefix={arXiv}}

@inproceedings{qi2026deeper,
 title={Towards the Training of Deeper Predictive Coding Neural Networks},
 author={Qi, Chang and Forasassi, Matteo and Lukasiewicz, Thomas and Salvatori, Tommaso},
 booktitle={International Conference on Machine Learning},
 volume={306}, pages={100334--100362}, year={2026}, publisher={PMLR},
 sourceurl={https://proceedings.mlr.press/v306/qi26f.html}}

@inproceedings{goemaere2026epc,
 title={e{PC}: Fast and Deep Predictive Coding in Digital Simulation},
 author={Goemaere, C{\'e}dric and Oliviers, Gaspard and Bogacz, Rafal and Demeester, Thomas},
 booktitle={International Conference on Machine Learning},
 volume={306}, pages={35407--35442}, year={2026}, publisher={PMLR},
 sourceurl={https://proceedings.mlr.press/v306/goemaere26a.html}}

@article{kerjan2026imagenet,
 title={Training a Predictive Coding Network on {ImageNet} Using Equilibrium Propagation},
 author={Kerjan, Tugdual and H{\o}ier, Rasmus and Scellier, Benjamin},
 journal={\href{https://arxiv.org/abs/2606.03584}{arXiv:2606.03584}}, year={2026}, eprint={2606.03584}, archivePrefix={arXiv}}

@article{gunther2020layer,
 title={Layer-Parallel Training of Deep Residual Neural Networks},
 author={G{\"u}nther, Stefanie and Ruthotto, Lars and Schroder, Jacob B. and Cyr, Eric C. and Gauger, Nicolas R.},
 journal={SIAM Journal on Mathematics of Data Science}, volume={2}, number={1}, pages={1--23},
 year={2020}, doi={10.1137/19M1247620}, sourceurl={https://arxiv.org/abs/1812.04352}}

@article{falgout2014mgrit,
 title={Parallel Time Integration with Multigrid},
 author={Falgout, Robert D. and Friedhoff, Stephanie and Kolev, Tzanio V. and MacLachlan, Scott P. and Schroder, Jacob B.},
 journal={SIAM Journal on Scientific Computing}, volume={36}, number={6}, pages={C635--C661},
 year={2014}, doi={10.1137/130944230}}

@misc{manteuffel2019reduction,
      title={Nonsymmetric Reduction-based Algebraic Multigrid}, 
      author={Thomas A. Manteuffel and Steffen Munzenmaier and John Ruge and Ben S. Southworth},
      year={2019},
      eprint={1704.05001},
      archivePrefix={arXiv},
      primaryClass={math.NA},
      url={https://arxiv.org/abs/1704.05001}, 
}

@article{Rosenbaum_2022,
 title={On the relationship between predictive coding and backpropagation},
 author={Rosenbaum, Robert}, journal={PLOS ONE}, year={2022},
 volume={17}, number={3}, pages={e0266102}, doi={10.1371/journal.pone.0266102}}

@inproceedings{pinchetti2025bench,
 title={Benchmarking Predictive Coding Networks -- Made Simple},
 author={Pinchetti, Luca and Qi, Chang and Lokshyn, Oleh and Oliviers, Gaspard and Emde, Cornelius and Tang, Mufeng and M'Charrak, Amine and Frieder, Simon and Menzat, Bayar and Bogacz, Rafal and Lukasiewicz, Thomas and Salvatori, Tommaso},
 booktitle={International Conference on Learning Representations}, year={2025},
 sourceurl={https://openreview.net/pdf?id=sahQq2sH5x}}

@inproceedings{he2015residual,
 title={Deep Residual Learning for Image Recognition},
 author={He, Kaiming and Zhang, Xiangyu and Ren, Shaoqing and Sun, Jian},
 booktitle={IEEE Conference on Computer Vision and Pattern Recognition},
 pages={770--778}, year={2016}, eprint={1512.03385}, archivePrefix={arXiv}}

@inproceedings{simonyan2014very,
 title={Very Deep Convolutional Networks for Large-Scale Image Recognition},
 author={Simonyan, Karen and Zisserman, Andrew},
 booktitle={International Conference on Learning Representations},
 year={2015}, eprint={1409.1556}, archivePrefix={arXiv}}

@article{millidge2020predictivecodingapproximatesbackprop,
 title={Predictive Coding Approximates Backprop Along Arbitrary Computation Graphs},
 author={Millidge, Beren and Tschantz, Alexander and Buckley, Christopher L.},
 journal={Neural Computation}, year={2022}, volume={34}, number={6},
 pages={1329--1368}, doi={10.1162/neco_a_01497}}

@article{vanzwol2026predictivecodingnetworksinference,
 title={Predictive Coding Networks and Inference Learning: Tutorial and Survey},
 author={van Zwol, Bj{\"o}rn and Jefferson, Ro and van den Broek, Egon L.},
 journal={ACM Computing Surveys}, volume={58}, number={10}, articleno={257},
 pages={1--47}, year={2026}, doi={10.1145/3797870}}

@article{innocenti2025mupcscalingpredictivecoding,
 title={{$\mu$PC}: Scaling Predictive Coding to 100+ Layer Networks},
 author={Innocenti, Francesco and Achour, El Mehdi and Buckley, Christopher L.},
 journal={\href{https://arxiv.org/abs/2505.13124}{arXiv:2505.13124}}, year={2025}, eprint={2505.13124}, archivePrefix={arXiv}}

@article{li2026studyhiddenstateoptimizationorder,
 title={A Study of Hidden-State Optimization Order in Predictive Coding Networks},
 author={Li, Xueyuan and Vargas, Danilo Vasconcellos},
 journal={\href{https://arxiv.org/abs/2609.00686}{arXiv:2609.00686}}, year={2026}, eprint={2609.00686}, archivePrefix={arXiv}}

@article{Rumelhart_1986, title={Learning representations by back-propagating errors}, volume={323}, DOI={10.1038/323533a0}, number={6088}, journal={Nature}, publisher={Springer Science and Business Media LLC}, author={Rumelhart, David E. and Hinton, Geoffrey E. and Williams, Ronald J.}, year={1986}, pages={533--536} }

@misc{Scellier_2017,
      title={Equilibrium Propagation: Bridging the Gap Between Energy-Based Models and Backpropagation}, 
      author={Benjamin Scellier and Yoshua Bengio},
      year={2017},
      eprint={1602.05179},
      archivePrefix={arXiv},
      primaryClass={cs.LG},
      url={https://arxiv.org/abs/1602.05179}, 
}

@misc{Lillicrap_2016,
      title={Random feedback weights support learning in deep neural networks}, 
      author={Timothy P. Lillicrap and Daniel Cownden and Douglas B. Tweed and Colin J. Akerman},
      year={2014},
      eprint={1411.0247},
      archivePrefix={arXiv},
      primaryClass={q-bio.NC},
      url={https://arxiv.org/abs/1411.0247}, 
}

@article{Oja_1982, title={Simplified neuron model as a principal component analyzer}, volume={15}, DOI={10.1007/bf00275687}, number={3}, journal={Journal of Mathematical Biology}, publisher={Springer Science and Business Media LLC}, author={Oja, Erkki}, year={1982}, pages={267--273} }

@article{Brandt_1977, title={Multi-level adaptive solutions to boundary-value problems}, volume={31}, DOI={10.1090/s0025-5718-1977-0431719-x}, number={138}, journal={Mathematics of Computation}, publisher={American Mathematical Society (AMS)}, author={Brandt, Achi}, year={1977}, pages={333--390} }

@article{He_2019, title={{MgNet}: A unified framework of multigrid and convolutional neural network}, volume={62}, DOI={10.1007/s11425-019-9547-2}, number={7}, journal={Science China Mathematics}, publisher={Springer Science and Business Media LLC}, author={He, Juncai and Xu, Jinchao}, year={2019}, pages={1331--1354} }

@article{Rao_1999, title={Predictive coding in the visual cortex: a functional interpretation of some extra-classical receptive-field effects}, volume={2}, DOI={10.1038/4580}, number={1}, journal={Nature Neuroscience}, publisher={Springer Science and Business Media LLC}, author={Rao, Rajesh P. N. and Ballard, Dana H.}, year={1999}, pages={79--87} }

@INPROCEEDINGS{deng2009imagenet,
  author={Deng, Jia and Dong, Wei and Socher, Richard and Li, Li-Jia and Li, Kai and Fei-Fei, Li},
  booktitle={2009 IEEE Conference on Computer Vision and Pattern Recognition},
  title={{ImageNet}: A large-scale hierarchical image database},
  year={2009},
  volume={},
  number={},
  pages={248--255},
  doi={10.1109/CVPR.2009.5206848}
}

@article{bcm1982,
 title={Theory for the Development of Neuron Selectivity: Orientation Specificity and Binocular Interaction in Visual Cortex},
 author={Bienenstock, E. L. and Cooper, L. N. and Munro, P. W.},
 journal={Journal of Neuroscience}, volume={2}, number={1}, pages={32--48}, year={1982}, pmid={7054394}}

@article{friston2005theory,
 title={A Theory of Cortical Responses},
 author={Friston, Karl},
 journal={Philosophical Transactions of the Royal Society B: Biological Sciences},
 volume={360}, number={1456}, pages={815--836}, year={2005}, doi={10.1098/rstb.2005.1622}}

@article{bogacz2017tutorial,
 title={A Tutorial on the Free-Energy Framework for Modelling Perception and Learning},
 author={Bogacz, Rafal}, journal={Journal of Mathematical Psychology},
 volume={76}, pages={198--211}, year={2017}, doi={10.1016/j.jmp.2015.11.003}}

@inproceedings{nokland2016direct,
 title={Direct Feedback Alignment Provides Learning in Deep Neural Networks},
 author={N{\o}kland, Arild},
 booktitle={Advances in Neural Information Processing Systems}, volume={29}, year={2016}}

@inproceedings{nokland2019local,
 title={Training Neural Networks with Local Error Signals},
 author={N{\o}kland, Arild and Eidnes, Lars Hiller},
 booktitle={International Conference on Machine Learning}, volume={97}, pages={4839--4850}, publisher={PMLR}, year={2019}}

@inproceedings{belilovsky2020greedy,
 title={Decoupled Greedy Learning of {CNNs}},
 author={Belilovsky, Eugene and Eickenberg, Michael and Oyallon, Edouard},
 booktitle={International Conference on Machine Learning}, volume={119}, pages={736--745}, publisher={PMLR}, year={2020}}

@inproceedings{meulemans2020target,
 title={A Theoretical Framework for Target Propagation},
 author={Meulemans, Alexander and Carzaniga, Francesco S. and Suykens, Johan A. K. and Sacramento, Jo{\~a}o and Grewe, Benjamin F.},
 booktitle={Advances in Neural Information Processing Systems}, volume={33}, year={2020}}

@article{laborieux2021ep,
 title={Scaling Equilibrium Propagation to Deep {ConvNets} by Drastically Reducing Its Gradient Estimator Bias},
 author={Laborieux, Axel and Ernoult, Maxence and Scellier, Benjamin and Bengio, Yoshua and Grollier, Julie and Querlioz, Damien},
 journal={Frontiers in Neuroscience}, volume={15}, pages={633674}, year={2021}, doi={10.3389/fnins.2021.633674}}

@article{song2024prospective,
 title={Inferring Neural Activity Before Plasticity as a Foundation for Learning Beyond Backpropagation},
 author={Song, Yuhang and Millidge, Beren and Salvatori, Tommaso and Lukasiewicz, Thomas and Xu, Zhenghua and Bogacz, Rafal},
 journal={Nature Neuroscience}, volume={27}, pages={348--358}, year={2024}, doi={10.1038/s41593-023-01514-1}}

@inproceedings{song2020exact,
 title={Can the Brain Do Backpropagation? {E}xact Implementation of Backpropagation in Predictive Coding Networks},
 author={Song, Yuhang and Lukasiewicz, Thomas and Xu, Zhenghua and Bogacz, Rafal},
 booktitle={Advances in Neural Information Processing Systems}, volume={33}, year={2020}}

@inproceedings{salvatori2022graphs,
 title={Learning on Arbitrary Graph Topologies via Predictive Coding},
 author={Salvatori, Tommaso and Pinchetti, Luca and Millidge, Beren and Song, Yuhang and Bao, Tianyi and Bogacz, Rafal and Lukasiewicz, Thomas},
 booktitle={Advances in Neural Information Processing Systems}, volume={35}, year={2022}}

@inproceedings{frieder2022convergence,
 title={(Non-)Convergence Results for Predictive Coding Networks},
 author={Frieder, Simon and Lukasiewicz, Thomas},
 booktitle={International Conference on Machine Learning}, volume={162}, pages={6793--6810}, publisher={PMLR}, year={2022}}

@inproceedings{salvatori2024ipc,
 title={A Stable, Fast, and Fully Automatic Learning Algorithm for Predictive Coding Networks},
 author={Salvatori, Tommaso and Song, Yuhang and Yordanov, Yordan and Millidge, Beren and Sha, Lei and Emde, Cornelius and Xu, Zhenghua and Bogacz, Rafal and Lukasiewicz, Thomas},
 booktitle={International Conference on Learning Representations}, year={2024}}

@inproceedings{ha2026meta,
 title={Stable and Scalable Deep Predictive Coding Networks with Meta-Prediction Errors},
 author={Ha, Myoung Hoon and Kim, Hyunjun and Sung, Yoondo and Jo, Youngha and Kang, Min and Lee, Sang Wan},
 booktitle={International Conference on Learning Representations}, year={2026}}

@inproceedings{innocenti2026limits,
 title={On the Infinite Width and Depth Limits of Predictive Coding Networks},
 author={Innocenti, Francesco and Achour, El Mehdi and Bogacz, Rafal},
 booktitle={International Conference on Machine Learning}, volume={306}, pages={49761--49799}, publisher={PMLR}, year={2026}}

@article{beumer2026natural,
 title={Natural Gradient Learning in Predictive Coding through Lateral Circuits},
 author={Beumer, Lhea and de Haan, Sander and Pokel, Niclas and Vilimelis Aceituno, Pau and Grewe, Benjamin F.},
 journal={\href{https://arxiv.org/abs/2611.16666}{arXiv:2611.16666}}, year={2026}, eprint={2611.16666}, archivePrefix={arXiv}}

@inproceedings{ke2017multigrid,
 title={Multigrid Neural Architectures},
 author={Ke, Tsung-Wei and Maire, Michael and Yu, Stella X.},
 booktitle={IEEE Conference on Computer Vision and Pattern Recognition}, year={2017}}

@article{eliasof2023mgic,
 title={{MGIC}: Multigrid-in-Channels Neural Network Architectures},
 author={Eliasof, Moshe and Ephrath, Jonathan and Ruthotto, Lars and Treister, Eran},
 journal={SIAM Journal on Scientific Computing}, volume={45}, number={3}, pages={S307--S328}, year={2023}, doi={10.1137/21M1430194}}

@incollection{powell1969method,
 title={A Method for Nonlinear Constraints in Minimization Problems},
 author={Powell, M. J. D.},
 booktitle={Optimization},
 editor={Fletcher, R.},
 pages={283--298}, year={1969}, publisher={Academic Press}}

@inproceedings{chang2018multilevel,
 title={Multi-level Residual Networks from Dynamical Systems View},
 author={Chang, Bo and Meng, Lili and Haber, Eldad and Tung, Frederick and Begert, David},
 booktitle={International Conference on Learning Representations}, year={2018}}

@article{hestenes1969multiplier,
 title={Multiplier and Gradient Methods},
 author={Hestenes, Magnus R.},
 journal={Journal of Optimization Theory and Applications}, volume={4}, pages={303--320}, year={1969}, doi={10.1007/BF00927673}}

@article{hoerl1970ridge,
 title={Ridge Regression: Biased Estimation for Nonorthogonal Problems},
 author={Hoerl, Arthur E. and Kennard, Robert W.},
 journal={Technometrics}, volume={12}, number={1}, pages={55--67}, year={1970}, doi={10.1080/00401706.1970.10488634}}

@techreport{krizhevsky2009learning,
 title={Learning Multiple Layers of Features from Tiny Images}, author={Krizhevsky, Alex},
 institution={University of Toronto}, year={2009}}

@techreport{le2015tiny,
 title={Tiny {ImageNet} Visual Recognition Challenge},
 author={Le, Ya and Yang, Xuan}, institution={Stanford University}, type={{CS231n} project report}, year={2015},
 url={https://cs231n.stanford.edu/reports/2015/pdfs/yle_project.pdf}}

@article{salvatori2021exact,
 title={Predictive Coding Can Do Exact Backpropagation on Convolutional and Recurrent Neural Networks},
 author={Tommaso Salvatori and Yuhang Song and Thomas Lukasiewicz and Rafal Bogacz and Zhenghua Xu},
 journal={\href{https://arxiv.org/abs/2103.03725}{arXiv:2103.03725}}, year={2021}, eprint={2103.03725}, archivePrefix={arXiv}}

@article{millidge2022framework,
 title={A Theoretical Framework for Inference and Learning in Predictive Coding Networks},
 author={Beren Millidge and Yuhang Song and Tommaso Salvatori and Thomas Lukasiewicz and Rafal Bogacz},
 journal={\href{https://arxiv.org/abs/2207.12316}{arXiv:2207.12316}}, year={2022}, eprint={2207.12316}, archivePrefix={arXiv}}

@article{casnici2026direct,
 title={Accelerated Predictive Coding Networks via Direct {Kolen--Pollack} Feedback Alignment},
 author={Davide Casnici and Martin Lefebvre and Justin Dauwels and Charlotte Frenkel},
 journal={\href{https://arxiv.org/abs/2602.15571}{arXiv:2602.15571}}, year={2026}, eprint={2602.15571}, archivePrefix={arXiv}}

@article{mohammadi2026highways,
 title={Error Highways: Scaling Predictive Coding to Very Deep Networks},
 author={Amirhossein Mohammadi and Alexander G. Ororbia},
 journal={\href{https://arxiv.org/abs/2606.22744}{arXiv:2606.22744}}, year={2026}, eprint={2606.22744}, archivePrefix={arXiv}}

@misc{baskakovs2026closed,
      title={Closed-form predictive coding via hierarchical Gaussian filters}, 
      author={Aleksandrs Baskakovs and Sylvain Estebe and Kenneth Enevoldsen and Kristoffer Nielbo and Chris Mathys and Nicolas Legrand},
      year={2026},
      eprint={2605.20293},
      archivePrefix={arXiv},
      primaryClass={cs.LG},
      url={https://arxiv.org/abs/2605.20293}, 
}

@article{cyr2019multilevel,
 title={Multilevel Initialization for Layer-Parallel Deep Neural Network Training},
 author={Eric C. Cyr and Stefanie G{\"u}nther and Jacob B. Schroder},
 journal={\href{https://arxiv.org/abs/1912.08974}{arXiv:1912.08974}}, year={2019}, eprint={1912.08974}, archivePrefix={arXiv}}

@article{kirby2020nonlinear,
 title={Layer-Parallel Training with {GPU} Concurrency of Deep Residual Neural Networks via Nonlinear Multigrid},
 author={Andrew C. Kirby and Siddharth Samsi and Michael Jones and Albert Reuther and Jeremy Kepner and Vijay Gadepally},
 journal={\href{https://arxiv.org/abs/2007.07336}{arXiv:2007.07336}}, year={2020}, eprint={2007.07336}, archivePrefix={arXiv}}

@misc{planta2021mgopt,
      title={Training of deep residual networks with stochastic MG/OPT}, 
      author={Cyrill von Planta and Alena Kopanicakova and Rolf Krause},
      year={2021},
      eprint={2108.04052},
      archivePrefix={arXiv},
      primaryClass={cs.LG},
      url={https://arxiv.org/abs/2108.04052}, 
}

@misc{jiang2026parallel,
      title={Layer-Parallel Training for Transformers}, 
      author={Shuai Jiang and Marc Salvadó-Benasco and Eric C. Cyr and Alena Kopaničáková and Rolf Krause and Jacob B. Schroder},
      year={2026},
      eprint={2601.09026},
      archivePrefix={arXiv},
      primaryClass={cs.LG},
      url={https://arxiv.org/abs/2601.09026}, 
}

@article{lee2014difference,
 title={Difference Target Propagation},
 author={Dong-Hyun Lee and Saizheng Zhang and Asja Fischer and Yoshua Bengio},
 journal={\href{https://arxiv.org/abs/1412.7525}{arXiv:1412.7525}}, year={2014}, eprint={1412.7525}, archivePrefix={arXiv}}

@inproceedings{lecun1988framework,
 title={A Theoretical Framework for Back-Propagation},
 author={LeCun, Yann},
 booktitle={Proceedings of the 1988 Connectionist Models Summer School},
 pages={21--28}, year={1988}, publisher={Morgan Kaufmann}}

@article{bornemann1996cascadic,
 title={The cascadic multigrid method for elliptic problems},
 author={Bornemann, Folkmar A. and Deuflhard, Peter},
 journal={Numerische Mathematik},
 volume={75}, pages={135--152}, year={1996}, doi={10.1007/s002110050234}}

@article{shaidurov1996cascadic,
 title={Some Estimates of the Rate of Convergence for the Cascadic Conjugate-Gradient Method},
 author={Shaidurov, V. V.},
 journal={Computers \& Mathematics with Applications},
 volume={31}, number={4--5}, pages={161--171}, year={1996}, doi={10.1016/0898-1221(95)00228-6}}

@article{braess1999cascadic,
 title={A Cascadic Multigrid Algorithm for the {Stokes} Equations},
 author={Braess, Dietrich and Dahmen, Wolfgang},
 journal={Numerische Mathematik},
 volume={82}, number={2}, pages={179--191}, year={1999}, doi={10.1007/s002110050416}}

@book{briggs2000multigrid,
 title={A Multigrid Tutorial},
 author={Briggs, William L. and Henson, Van Emden and McCormick, Steve F.},
 edition={2nd},
 publisher={SIAM},
 year={2000},
 doi={10.1137/1.9780898719505}}

@book{trottenberg2001multigrid,
 title={Multigrid},
 author={Trottenberg, Ulrich and Oosterlee, Cornelius W. and Sch{\"u}ller, Anton},
 publisher={Academic Press},
 year={2001}}

@book{saad2003iterative,
 title={Iterative Methods for Sparse Linear Systems},
 author={Saad, Yousef},
 edition={2nd},
 publisher={SIAM},
 year={2003},
 doi={10.1137/1.9780898718003}}

@book{bertsekas1982constrained,
 title={Constrained Optimization and {Lagrange} Multiplier Methods},
 author={Bertsekas, Dimitri P.},
 publisher={Academic Press},
 year={1982}}

@book{beck2017first,
 title={First-Order Methods in Optimization},
 author={Beck, Amir},
 publisher={SIAM},
 year={2017},
 doi={10.1137/1.9781611974997}}

@inproceedings{finn2017maml,
 title={Model-Agnostic Meta-Learning for Fast Adaptation of Deep Networks},
 author={Finn, Chelsea and Abbeel, Pieter and Levine, Sergey},
 booktitle={International Conference on Machine Learning},
 volume={70},
 pages={1126--1135},
 publisher={PMLR},
 year={2017}}

@article{nichol2018firstorder,
 title={On First-Order Meta-Learning Algorithms},
 author={Nichol, Alex and Achiam, Joshua and Schulman, John},
 journal={\href{https://arxiv.org/abs/1803.02999}{arXiv:1803.02999}},
 year={2018},
 eprint={1803.02999},
 archivePrefix={arXiv}}

@inproceedings{liu2019darts,
 title={{DARTS}: Differentiable Architecture Search},
 author={Liu, Hanxiao and Simonyan, Karen and Yang, Yiming},
 booktitle={International Conference on Learning Representations},
 year={2019}}

@inproceedings{lorraine2020optimizing,
 title={Optimizing Millions of Hyperparameters by Implicit Differentiation},
 author={Lorraine, Jonathan and Vicol, Paul and Duvenaud, David},
 booktitle={International Conference on Artificial Intelligence and Statistics},
 volume={108},
 pages={1540--1552},
 publisher={PMLR},
 year={2020}}

@misc{fung2022jfb,
      title={JFB: Jacobian-Free Backpropagation for Implicit Networks}, 
      author={Samy Wu Fung and Howard Heaton and Qiuwei Li and Daniel McKenzie and Stanley Osher and Wotao Yin},
      year={2021},
      eprint={2103.12803},
      archivePrefix={arXiv},
      primaryClass={cs.LG},
      url={https://arxiv.org/abs/2103.12803}, 
}

@inproceedings{veit2016residual,
 title={Residual Networks Behave Like Ensembles of Relatively Shallow Networks},
 author={Veit, Andreas and Wilber, Michael and Belongie, Serge},
 booktitle={Advances in Neural Information Processing Systems},
 volume={29},
 year={2016}}

@inproceedings{fagnou2025highway,
 title={Accelerated Training through Iterative Gradient Propagation Along the Residual Path},
 author={Fagnou, Erwan and Caillon, Paul and Delattre, Blaise and Allauzen, Alexandre},
 booktitle={International Conference on Learning Representations},
 year={2025}}
\clearpage
\appendix
\onecolumn
\raggedbottom
\section{Augmented Lagrangian Formulation of Predictive Coding}
\label{app:pc_alm}

Consider the input stem $f_0$ and the $n$ network blocks $f_1,\ldots,f_n$ in Section~\ref{sec:setup}, where each block $f_i(\cdot;\bm{\theta}_i)$ is parameterized by weights $\bm{\theta}_i$.
Given a minibatch $(\mathbf{x},\mathbf{y})$ with $\mathbf{h}_{-1}=\mathbf{x}$, the blockwise prediction errors are
\begin{equation}
    \mathbf{c}_i(\mathbf{h})=\mathbf{h}_i-f_i(\mathbf{h}_{i-1};\bm{\theta}_i),
    \qquad 0\leq i\leq n,
    \label{eq:app_prediction}
\end{equation}
and the classification loss $\ell(\mathbf{h}_n,\mathbf{y})$ depends directly only on the output activities $\mathbf{h}_n$.
Stacking each block's activities and prediction errors into column vectors gives $\mathbf{h}$ and $\mathbf{c}(\mathbf{h})=\mathbf{h}-\mathbf{f}(\mathbf{h},\mathbf{x})$.

Introducing a Lagrange multiplier $\bm{\lambda}_i$ of the same dimension as $\mathbf{h}_i$ for each constraint $\mathbf{c}_i(\mathbf{h})=\mathbf{0}$, we reformulate the constrained optimization problem in Equation~\eqref{eq:constrained} as the following minimax problem using an augmented Lagrangian~\citep{hestenes1969multiplier,powell1969method,bertsekas1982constrained,seely2026alm}:
\begin{equation}
    \begin{gathered}
        \min_{\mathbf{h}}\max_{\bm{\lambda}}\;
        \mathcal{L}_\rho(\mathbf{h},\bm{\lambda}),\\
        \begin{aligned}
            \mathcal{L}_\rho(\mathbf{h},\bm{\lambda})
            &=\ell(\mathbf{h}_n,\mathbf{y})
            +\bm{\lambda}^\top\mathbf{c}(\mathbf{h})
            +\frac{\rho}{2}\|\mathbf{c}(\mathbf{h})\|^2\\
            &=\ell(\mathbf{h}_n,\mathbf{y})
            +\sum_{i=0}^{n}\bm{\lambda}_i^\top\mathbf{c}_i(\mathbf{h})
            +\frac{\rho}{2}\sum_{i=0}^{n}\|\mathbf{c}_i(\mathbf{h})\|_2^2,
        \end{aligned}
    \end{gathered}
    \label{eq:app_alm_sum}
\end{equation}
where the neural activities $\mathbf{h}$ are the primal variables, the Lagrange multipliers $\bm{\lambda}$ are the dual variables, and $\rho>0$ denotes the penalty parameter.

\section{Analysis of Multigrid Credit Assignment}
\label{app:analysis}

\subsection{Credit Assignment on a Single Grid}
\label{app:single_grid}

Consider weighted Jacobi iteration on the finest grid $\mathcal{G}_0=\{0,\ldots,n\}$ with initial correction $\delta\mathbf{q}^{(0)}=\mathbf{0}$.
At forward initialization with $\bm{\lambda}=\mathbf{0}$, the right-hand side of Equation~\eqref{eq:system} reduces to $\mathbf{r}=\mathbf{b}$.
Since $\mathbf{b}_i=\mathbf{0}$ for $i<n$, only the output node can receive credit in the first iteration.
For every other node, Equation~\eqref{eq:jacobi} reduces to
\begin{equation}
    \delta\mathbf{q}_i^{(t+1)}
    =(1-\omega_0)\delta\mathbf{q}_i^{(t)}
    +\omega_0\mathbf{J}_{i+1,i}^{\top}\delta\mathbf{q}_{i+1}^{(t)},
    \qquad 0\leq i<n.
    \label{eq:app_single_update}
\end{equation}
Both terms use corrections from iteration $t$, so each iteration can extend the influence of the output loss by at most one block toward the input.
In particular,
\begin{equation}
    \delta\mathbf{q}_i^{(t)}=\mathbf{0}
    \qquad\text{for }0\leq t\leq n-i.
    \label{eq:app_first_credit}
\end{equation}
This holds at $t=0$ by initialization.
Suppose it holds at iteration $t$ for all nodes with $n-i\geq t$.
For any node with $n-i\geq t+1$, both $i$ and $i+1$ are at least $t$ blocks from the output, so both terms in Equation~\eqref{eq:app_single_update} vanish.
This proves Equation~\eqref{eq:app_first_credit} by induction.

Thus block $i$ cannot receive credit before iteration $n-i+1$.
Even with all nodes updated in parallel, reaching the input stem requires at least $n+1$ iterations.

\subsection{Preserving the Residual Vector During Coarsening}
\label{app:schur}

To derive Equation~\eqref{eq:restriction}, consider coarsening from $\mathcal{G}_j$ to $\mathcal{G}_{j+1}$ and let $a<d$ be any two consecutive retained nodes on $\mathcal{G}_{j+1}$.
Write the nodes of $\mathcal{G}_j$ from $a$ to $d$ in order as $a=i_0<i_1<\cdots<i_m=d$.
On $\mathcal{G}_j$, Equation~\eqref{eq:coarse_row} (which reduces on $\mathcal{G}_0$ to Equation~\eqref{eq:block_system} with $\mathbf{T}_{i\leftarrow i+1}=\mathbf{J}_{i+1,i}^{\top}$) gives
\begin{equation}
    \delta\mathbf{q}_{j,i_s}
    -\mathbf{T}_{i_s\leftarrow i_{s+1}}\delta\mathbf{q}_{j,i_{s+1}}
    =\mathbf{r}_{j,i_s},
    \qquad 0\leq s<m.
    \label{eq:app_omitted}
\end{equation}
Successively substituting $\delta\mathbf{q}_{j,i_1},\ldots,\delta\mathbf{q}_{j,i_{m-1}}$ and using $\mathbf{T}_{a\leftarrow i_s}\mathbf{T}_{i_s\leftarrow i_{s+1}}=\mathbf{T}_{a\leftarrow i_{s+1}}$ from Equation~\eqref{eq:transfer_def} eliminates the omitted nodes $i_1,\ldots,i_{m-1}\in\mathcal{G}_j\setminus\mathcal{G}_{j+1}$ and yields
\begin{equation}
    \delta\mathbf{q}_{j,a}
    -\mathbf{T}_{a\leftarrow d}\delta\mathbf{q}_{j,d}
    =\mathbf{r}_{j,a}
     +\sum_{s=1}^{m-1}\mathbf{T}_{a\leftarrow i_s}\mathbf{r}_{j,i_s},
    \label{eq:app_restricted_rhs}
\end{equation}
whose right-hand side defines the exact coarse-grid residual $\mathbf{r}_{j+1,a}$.

At forward initialization, $\mathbf{c}(\mathbf{h})=\mathbf{0}$ and $\bm{\lambda}=\mathbf{0}$ imply $\mathbf{q}=\mathbf{0}$, so $\mathbf{r}_0=\mathbf{b}$ by Equation~\eqref{eq:system}, with $\mathbf{b}_i=\mathbf{0}$ for all $i<n$.
Because every coarse grid retains the output node $n$, every omitted intermediate node satisfies $i_s<d\leq n$.
By induction across levels $0\leq j<J$, $\mathbf{r}_{j,i_s}=\mathbf{0}$ for all $1\leq s<m$, and Equation~\eqref{eq:app_restricted_rhs} reduces to
\begin{equation}
    \mathbf{r}_{j+1,i}=\mathbf{r}_{j,i},
    \qquad i\in\mathcal{G}_{j+1},\quad 0\leq j<J.
    \label{eq:app_rhs_preserved}
\end{equation}
Equation~\eqref{eq:restriction} therefore preserves the exact right-hand side across all levels without any vector--Jacobian products.

A single Jacobi iteration on $\mathcal{G}_0$ before coarsening would instead give $\delta\mathbf{q}^{(1)}=\omega_0\mathbf{b}$ and leave the residual vector
\begin{equation}
    \mathbf{b}-\mathbf{A}\delta\mathbf{q}^{(1)}
    =(1-\omega_0)\mathbf{b}+\omega_0\mathbf{J}^{\top}\mathbf{b}.
    \label{eq:app_presmoothing}
\end{equation}
The second term contributes $\omega_0\mathbf{J}_{n,n-1}^{\top}\mathbf{b}_n$ at node $n-1$.
If $\mathcal{G}_1$ omits node $n-1$, Equation~\eqref{eq:restriction} discards the resulting contribution $\mathbf{T}_{a\leftarrow n-1}(\omega_0\mathbf{J}_{n,n-1}^{\top}\mathbf{b}_n)$ in Equation~\eqref{eq:app_restricted_rhs} whenever it is nonzero.
By coarsening before the first Jacobi iteration, \method preserves the right-hand side at every level and refines the credit corrections after prolongation.

\subsection{Number of Update Steps per Multigrid Cycle}
\label{app:complexity}

In \method, multi-block transfers ($d-a>1$) in the Jacobi update of Equation~\eqref{eq:jacobi} and the prolongation of Equation~\eqref{eq:interp} apply the calibrated first-order credit transfer operator $\widehat{\mathbf{T}}_{a\leftarrow d}$ in Equation~\eqref{eq:proxy}, which requires a single local vector--Jacobian product (VJP) per node (as do adjacent-block transfers with $d-a=1$).
Because each node in Equation~\eqref{eq:jacobi} depends only on credit corrections from the preceding iteration, and each node in Equation~\eqref{eq:interp} depends only on the solution from the preceding coarser grid, all nodes on a grid can be updated in parallel.
Each Jacobi iteration or prolongation across adjacent grids therefore constitutes one parallel local update step, while coarsening via Equation~\eqref{eq:restriction} copies only retained entries of $\mathbf{r}_0=\mathbf{b}$ and requires no VJP evaluations.

Let $N_j=|\mathcal{G}_j|$ denote the number of nodes on grid $\mathcal{G}_j$, with $N_0=n+1$ including the input stem.
Since each coarsening step removes at least a constant fraction of the nodes, the ratios $N_{j+1}/N_j$ may vary across levels but share an upper bound $\kappa<1$ independent of $n$.
Applying $N_{j+1}\leq\kappa N_j$ recursively gives
\begin{equation}
    1\leq N_J\leq\kappa^J(n+1),
    \qquad
    J\leq\frac{\log(n+1)}{\log(1/\kappa)}.
    \label{eq:app_levels}
\end{equation}

Starting from $\mathcal{G}_J$, a cycle performs $\nu_J$ Jacobi iterations on the coarsest grid, followed across $j=J-1,\ldots,0$ by $J$ prolongation steps and $\nu_j$ post-smoothing iterations on each finer grid $\mathcal{G}_j$.
If the coarsest grid has a bounded number of nodes, a constant number of Jacobi iterations suffices for credit to span that grid.
For a fixed upper bound $\nu_{\max}$ on the number of iterations per level, Equation~\eqref{eq:app_levels} bounds the number of parallel update steps per cycle by
\begin{equation}
    S=J+\sum_{j=0}^{J}\nu_j
    \leq (1+\nu_{\max})J+\nu_{\max}
    \leq (1+\nu_{\max})\frac{\log(n+1)}{\log(1/\kappa)}+\nu_{\max}
    =\mathcal{O}(\log n).
    \label{eq:app_stages}
\end{equation}
By extending the coarse-grid solution to successively finer grids, \method thus allows credit from the output to reach blocks near the input in $\mathcal{O}(\log n)$ update steps.

\section{Analysis of First-Order Credit Transfer}
\label{app:transfer_analysis}
\label{app:fit}

For a given pair of nodes $a<d$ and sampled calibration vectors $\{\mathbf{v}_k\}$, recall from Section~\ref{sec:proxy} that $\mathbf{y}_k=\mathbf{T}_{a\leftarrow d}\mathbf{v}_k$ and $\mathbf{w}_k=\mathbf{J}_{d,d-1}^{\top}\mathbf{v}_k$.
Differentiating the regularized least-squares objective in Equation~\eqref{eq:ridge} with respect to $\alpha$ and $\beta$ and setting the partial derivatives to zero gives the two optimality conditions
\begin{equation}
    \begin{aligned}
        \sum_k\langle\mathbf{v}_k,\mathbf{y}_k-\widehat{\mathbf{y}}_k\rangle
            &=\gamma\alpha_{ad},\\
        \sum_k\langle\mathbf{w}_k,\mathbf{y}_k-\widehat{\mathbf{y}}_k\rangle
            &=\gamma\beta_{ad},
    \end{aligned}
    \qquad
    \widehat{\mathbf{y}}_k=\alpha_{ad}\mathbf{v}_k+\beta_{ad}\mathbf{w}_k.
    \label{eq:app_optimality}
\end{equation}
Expanding the fitted responses and collecting the coefficients yields Equation~\eqref{eq:normal2x2}.
Adding $\gamma\mathbf{I}$ to the Gram matrix of the stacked vectors $(\mathbf{v}_k)_k$ and $(\mathbf{w}_k)_k$ makes the coefficient matrix positive definite for $\gamma>0$, so the solution is unique.

Taking the sum of the two equalities in Equation~\eqref{eq:app_optimality} weighted by $\alpha_{ad}$ and $\beta_{ad}$, respectively, gives
\begin{equation}
    \sum_k\langle\widehat{\mathbf{y}}_k,\mathbf{y}_k\rangle
    =\sum_k\|\widehat{\mathbf{y}}_k\|_2^2
      +\gamma(\alpha_{ad}^2+\beta_{ad}^2)
    \geq 0.
    \label{eq:app_energy}
\end{equation}
This proves the first inequality in Equation~\eqref{eq:fit_bounds}.
Applying the Cauchy--Schwarz inequality to the stacked responses gives
\begin{equation}
    \sum_k\|\widehat{\mathbf{y}}_k\|_2^2
    \leq\sum_k\langle\widehat{\mathbf{y}}_k,\mathbf{y}_k\rangle
    \leq\left(\sum_k\|\widehat{\mathbf{y}}_k\|_2^2\right)^{1/2}
        \left(\sum_k\|\mathbf{y}_k\|_2^2\right)^{1/2}.
    \label{eq:app_cauchy}
\end{equation}
If every fitted response is zero, the second inequality in Equation~\eqref{eq:fit_bounds} holds immediately.
Otherwise, dividing by the norm of the stacked fitted responses and squaring gives
\begin{equation}
    \sum_k\|\widehat{\mathbf{y}}_k\|_2^2\leq\sum_k\|\mathbf{y}_k\|_2^2.
    \label{eq:app_norm}
\end{equation}
By Equation~\eqref{eq:app_energy}, the angle between the stacked fitted and exact responses is less than $90^\circ$ whenever the fitted responses are nonzero, while Equation~\eqref{eq:app_norm} rules out amplification of the total squared norm across the calibration set.

\end{document}